\documentclass[letterpaper]{article} 
\usepackage{aaai2027}  
\usepackage[hyphens]{url}  
\usepackage{graphicx} 
\usepackage{natbib}  
\usepackage{caption} 
\usepackage{algorithm}
\usepackage{algorithmic}

\usepackage{newfloat}
\usepackage{listings}
\DeclareCaptionStyle{ruled}{labelfont=normalfont,labelsep=colon,strut=off} 
\floatstyle{ruled}
\newfloat{listing}{tb}{lst}{}
\floatname{listing}{Listing}

\usepackage{booktabs}

\usepackage{multirow}
\usepackage{amsmath}
\usepackage{amssymb}
\usepackage{array}
\usepackage{makecell}
\usepackage{subcaption}
\usepackage{bm}
\usepackage{placeins}
\usepackage[table]{xcolor}
\definecolor{retaRowGray}{RGB}{235,235,235}
\definecolor{retaDeltaBlue}{RGB}{60,80,255}

\title{Mind the Covariance: Symmetric Positive Definite Manifold Recovery for Dataset Distillation}
\author{
    Jingxian Zhang\textsuperscript{\rm 1},
    Muquan Li\textsuperscript{\rm 2},
    Yan Zhang\textsuperscript{\rm 2},
    Jiakai Li\textsuperscript{\rm 2},\\
    Tao Tian\textsuperscript{\rm 2},
    Dongyang Zhang\textsuperscript{\rm 2}\corresponding,
    Shiwei Zhang\textsuperscript{\rm 2},
    Ke Qin\textsuperscript{\rm 1}
}
\affiliations{
    \textsuperscript{\rm 1}School of Computer Science and Engineering,
    University of Electronic Science and Technology of China, China\\
    \textsuperscript{\rm 2}Institute of Intelligent Computing, University of Electronic Science and Technology of China, China\\
    \{jingxian\_zhang, muquanli2023,zyan,ljk,taotian\}@std.uestc.edu.cn,
    \{dyzhang, shiwei.zhang, qinke\}@uestc.edu.cn
}

\begin{document}

\maketitle

\begin{abstract}
Decoupled dataset distillation improves scalability with frozen-teacher recovery, yet existing objectives mainly rely on BatchNorm (BN) statistics that aggregate training data into global channel-wise moments. We identify that such marginal recovery signal induces a \emph{Covariance Marginalization Effect} because it discards three types of covariance information: class-wise covariance centers, cross-channel interactions, and intra-class coverage. As a result, recovered images can match BN targets while losing class-wise structure and diversity. To address this issue, we propose Symmetric Positive Definite Manifold Recovery (SPDMR), a manifold-aware decoupled distillation framework that recovers synthetic data by modeling covariances of teacher responses on the SPD manifold. SPDMR first initializes recovery from representative covariance neighborhoods. It then aligns class-wise covariance centers with a log-Euclidean recovery objective. Moreover, tangent-spread matching preserves the real intra-class distribution around those centers, supplying class-aware covariance cues absent from BN-only recovery. Across widely used benchmarks, SPDMR consistently improves over representative decoupled baselines in our main comparison, with a 2.3-point average gain over the runner-up. To our knowledge, SPDMR first introduces SPD manifold into dataset distillation, improving the fidelity and transferability of distilled data in practical applications.
\end{abstract}
\begin{figure*}[t]
    \centering
    \includegraphics[width=\textwidth]{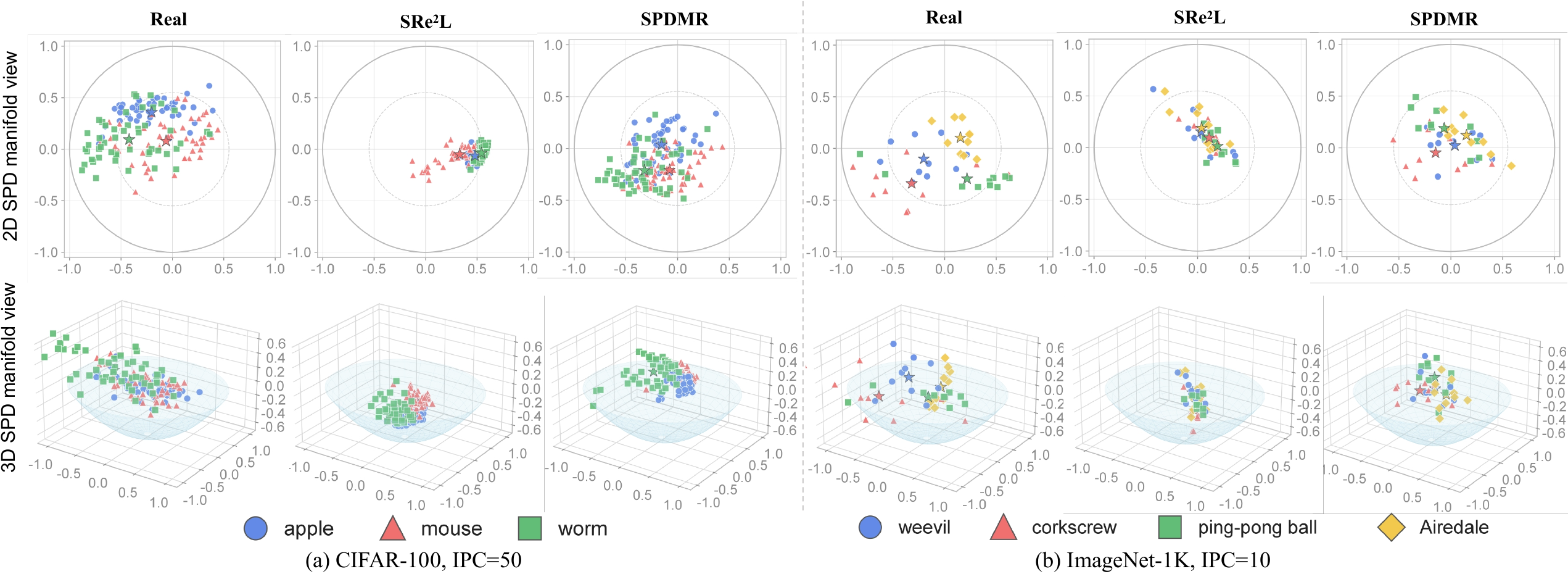}
    \caption{Two- and three-dimensional visualizations of recovered SPD covariance representations. Compared with SRe$^2$L, SPDMR better preserves class-wise covariance spread on CIFAR-100 and ImageNet-1K.}
    \label{fig:spd_vis}
\end{figure*}

%

\section{Introduction}
\label{sec:introduction}

Modern visual learning increasingly depends on large, high-resolution datasets, which improve model performance but make storage, transmission, and repeated training costly \cite{DBLP:conf/iccv/SunSSG17,DBLP:conf/mm/LiZ0XLQ24,zhao2025quark,shen2026one,zhao2026specquant,tian2026stpe,chunhui2026alignment}. Dataset distillation (DD) addresses this tension by compressing a large real dataset into a small synthetic set that can train models efficiently \cite{DBLP:journals/corr/abs-1811-10959,shen2026unified,DBLP:journals/corr/abs-2605-20606}. Traditional DD methods usually optimize synthetic images through gradient alignment \cite{DBLP:conf/iclr/ZhaoMB21}, training-trajectory alignment \cite{DBLP:conf/cvpr/Cazenavette00EZ22b,li2026efficient}, or feature-distribution alignment \cite{DBLP:conf/wacv/ZhaoB23,li2026beyond}. However, these formulations often require bilevel optimization, repeated real-data access, or long unrolled training, leading to substantial computation and memory costs during optimization.

Decoupled dataset distillation mitigates this scalability bottleneck by separating information extraction from image recovery~\cite{DBLP:conf/nips/YinXS23,Li_2026_CVPR}. 
A canonical example is SRe$^2$L~\cite{DBLP:conf/nips/YinXS23}, which first trains a teacher network on real data, then recovers synthetic images by matching the stored BatchNorm (BN) statistics and relabels them with the teacher's predictions. 
Subsequent methods further refine this paradigm. 
RDED~\cite{DBLP:conf/cvpr/SunSYL24} improves realism and diversity through optimization-free patch selection and stitching. 
INFER~\cite{DBLP:conf/iclr/0092DL025} improves budget allocation through inter-class feature compensation. 
FADRM~\cite{DBLP:journals/corr/abs-2506-24125} preserves local information through residual matching during recovery. 
Overall, these advances enrich the fixed signals used for image recovery, improving the efficiency and fidelity of large-scale decoupled distillation in practice.

Despite this progress, most decoupled DD methods still derive a substantial part of their recovery supervision from fixed BN statistics~\cite{DBLP:conf/nips/YinXS23,DBLP:journals/corr/abs-2506-24125}. 
This reliance exposes three limitations in the Euclidean BN-statistic space. 
(i) \textbf{Class-wise Covariance Anchors.} 
BN running statistics are accumulated globally over training batches, so the resulting targets are shared across classes and do not provide class-specific covariance supervision~\cite{DBLP:conf/nips/Xiao024,DBLP:conf/nips/YinXS23}. 
(ii) \textbf{Cross-channel Interactions.} 
BN statistics summarize teacher responses channel by channel, leaving unspecified how different channels vary together within a class~\cite{DBLP:conf/cvpr/HuangYLD18,DBLP:conf/iccv/LiZGLW25}. 
(iii) \textbf{Intra-class Coverage.} 
Matching fixed marginal statistics does not constrain how broadly each class should spread, which can cause synthetic samples to concentrate in a narrow class region~\cite{DBLP:conf/cvpr/ShenS0S25,DBLP:conf/wacv/MohantyRM26,DBLP:conf/nips/Du0HHZ24}. 
Thus, BN-based recovery remains efficient but provides weak supervision for preserving class structure and diversity.

\begin{figure}[t]
    \centering
    \includegraphics[width=\columnwidth,pagebox=cropbox]{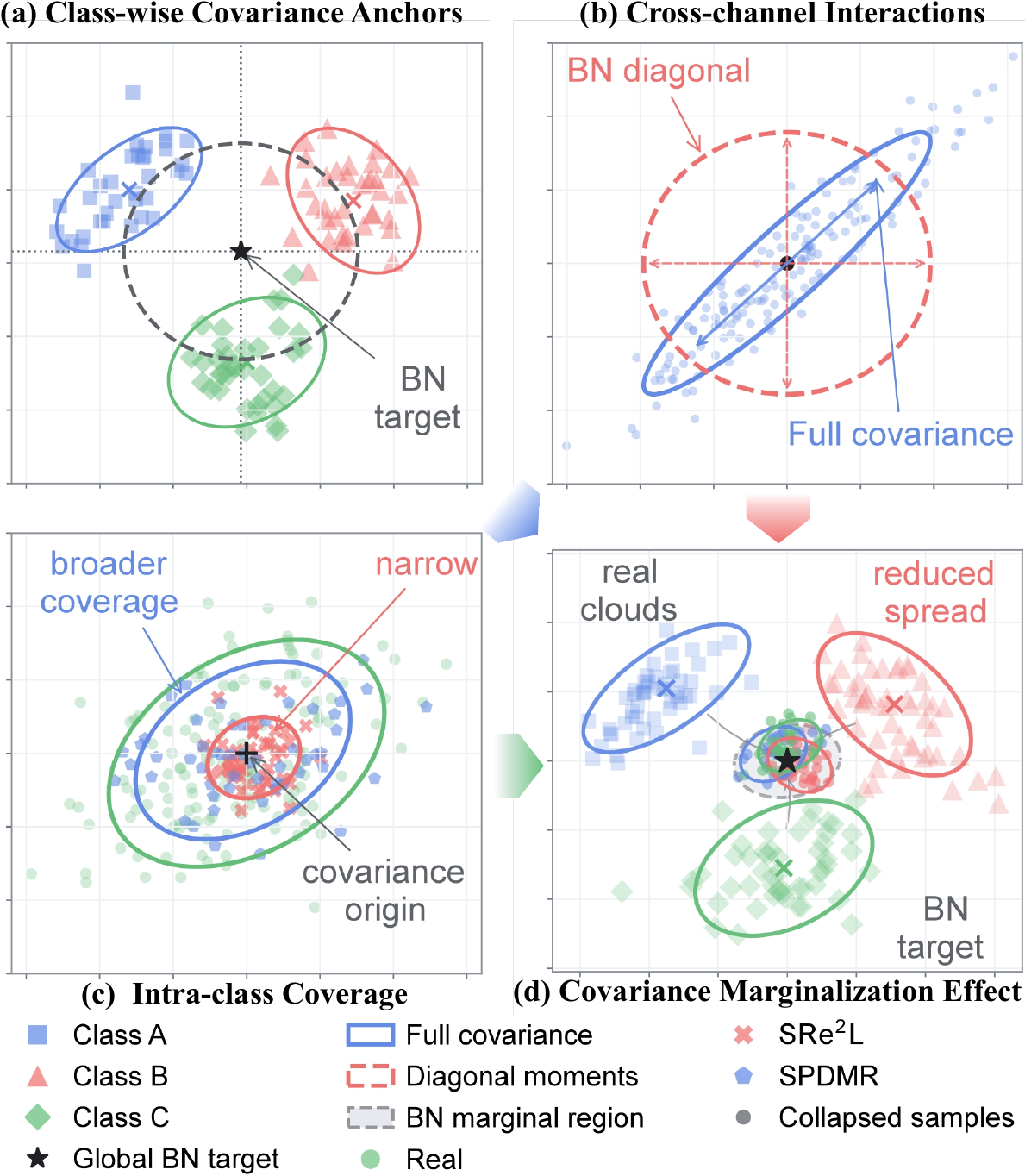}
    \caption{Visualization of the Covariance Marginalization Effect (CME). BN marginal constraints compress class-wise covariance geometry via global aggregation, diagonal projection, and spread contraction.}
    \label{fig:cme_vis}
\end{figure}

We make this issue explicit by mapping teacher responses to Symmetric Positive Definite (SPD) covariance space and observing what BN recovery loses there. We call the resulting problem the \emph{Covariance Marginalization Effect} (CME): BN recovery can satisfy global channel statistics while still losing class-wise covariance information. 
Fig.~\ref{fig:spd_vis} shows the visible symptom: comparing the Real column with the SRe$^2$L column, SRe$^2$L samples are squeezed into a narrower region, indicating that BN-compatible recovery does not fully cover the real class distribution. 
Fig.~\ref{fig:cme_vis} explains the cause. 
Fig.~\ref{fig:cme_vis}(a) shows that shared BN targets make class centers unclear. 
Fig.~\ref{fig:cme_vis}(b) illustrates this omission: the red BN-diagonal view uses horizontal and vertical projections to constrain each channel separately, while the blue full-covariance direction follows the oblique sample cloud, revealing the cross-channel variation omitted by BN statistics. 
Fig.~\ref{fig:cme_vis}(c) visualizes the coverage gap by contrasting a broad class neighborhood with a narrow region near the class covariance center, showing that marginal BN matching gives no cue for how much intra-class coverage should be retained.
Since these problems become explicit in SPD covariance space, the central question is whether decoupled DD recovery can be optimized in this space to address them directly.

To answer this question, we propose \textbf{SPDMR} (Symmetric Positive Definite Manifold Recovery), a manifold-aware decoupled distillation framework based on SPD covariance geometry. 
We first perform \textbf{Radial Utility Initialization (RUI)} by selecting real images from a useful radial covariance range around each class covariance center, filtering far-tail outliers while avoiding overly concentrated prototypes.
We then introduce \textbf{Geometric Covariance Recovery (GCR)}, where we represent each synthetic image using group-wise full covariance matrices of teacher responses and align synthetic class centers with their real counterparts in log-Euclidean tangent coordinates. 
Finally, we employ \textbf{Riemannian Tangent Spread Matching (RTSM)} to match the tangent-space spread of real and synthetic distributions around the corresponding class covariance center, thereby preserving local intra-class diversity.
Through this unified recovery process, we transform frozen-teacher covariance geometry into a coherent supervision signal that guides synthetic images to better preserve class locations, cross-channel interactions, and local coverage during recovery.

Our contributions are summarized as follows:
\begin{itemize}
    \item We are the first to introduce the SPD manifold into dataset distillation and identify the \emph{Covariance Marginalization Effect} (CME), which unifies three BN-statistic limitations: ambiguous class centers, suppressed cross-channel covariance, and contracted class spread.
    \item We propose SPDMR as a manifold-aware recovery framework. Its core objective combines \emph{Geometric Covariance Recovery} (GCR) for class-wise covariance-center alignment and \emph{Riemannian Tangent Spread Matching} (RTSM) for local spread preservation, with \emph{Radial Utility Initialization} (RUI) providing representative starts.
    \item Empirical evaluation on CIFAR-100, Tiny-ImageNet, and ImageNet-1K shows that SPDMR consistently improves over strong decoupled baselines, with better cross-architecture transfer, favorable training consumption, and clearer qualitative diversity.
\end{itemize}

\section{Related Works}
\label{sec:related-works}

\subsection{Dataset Distillation}
\label{sec:rw-dd}
Dataset distillation (DD) aims to synthesize a compact training set that preserves the utility of a large real dataset \cite{DBLP:journals/tmlr/SachdevaM23,DBLP:journals/pami/YuLW24,DBLP:conf/aaai/LiZDXQ25,DBLP:journals/tmm/LiMZBQL26,zhao2026twla,ma2026efficient}. Classical methods usually optimize synthetic images through three matching principles. Gradient matching \cite{DBLP:conf/iclr/ZhaoMB21} makes synthetic samples induce parameter-update directions similar to those produced by real samples. Trajectory matching \cite{DBLP:conf/cvpr/Cazenavette00EZ22b} aligns multi-step parameter evolution on synthetic data with expert trajectories generated by training on real data. Feature distribution matching \cite{DBLP:conf/wacv/ZhaoB23,DBLP:journals/corr/abs-2505-24623,zhao2026bwla} compares real and synthetic representations in a learned feature space, encouraging compact data to reproduce the distributional structure of real examples. 


\subsection{Decoupled Dataset Distillation}
\label{sec:rw-decoupled-dd}
Decoupled dataset distillation reduces the computational burden of bilevel DD by separating real-data information extraction from synthetic image recovery~\cite{DBLP:conf/nips/YinXS23}. 
A representative method is SRe$^2$L~\cite{DBLP:conf/nips/YinXS23}, which first trains a teacher network on real data, then recovers synthetic images by matching the stored BatchNorm (BN) statistics and relabels them using the teacher's predictions. 
Subsequent studies refine different stages of this paradigm.
EDC~\cite{DBLP:conf/nips/ShaoZCS24} improves the image recovery and relabeling recipes. 
RDED~\cite{DBLP:conf/cvpr/SunSYL24} enhances realism and diversity through optimization-free patch selection and stitching. 
INFER~\cite{DBLP:conf/iclr/0092DL025} optimizes synthetic-budget allocation through inter-class feature compensation. 
FADRM~\cite{DBLP:journals/corr/abs-2506-24125} introduces residual real-data anchors to preserve local information during pixel optimization. 
CIM~\cite{shang2026condensing} directly aligns real and synthetic data distributions to reduce information loss in large-scale condensation.
RETA~\cite{Li_2026_CVPR} further studies dynamic retrieval and topology alignment for stronger anchor-based recovery.
Collectively, these methods refine how teacher-derived signals are selected, compensated, or reused during image recovery. 
Nevertheless, the global BN targets underlying many recovery pipelines remain largely unchanged and provide limited supervision for class-wise covariance centers, cross-channel interactions, and intra-class coverage.
This limitation motivates a covariance-aware recovery objective that explicitly preserves joint channel relationships and class-wise spread in SPD covariance geometry.

\section{Method}
\label{sec:method}

\subsection{Problem Definition}
\label{sec:problem-definition}
\label{sec:cme}

\noindent\textbf{Decoupled DD.}
Given a large labeled set $\mathcal{D}_{\mathrm{real}}=\{(x_i,y_i)\}_{i=1}^{N}$, dataset distillation (DD) constructs a compact synthetic set $\mathcal{D}_{\mathrm{syn}}=\{(\tilde{x}_j,\tilde{y}_j)\}_{j=1}^{M}$ with $M\ll N$ \cite{DBLP:journals/corr/abs-1811-10959}.
Decoupled DD separates real-data information extraction from synthetic image recovery: it first extracts fixed teacher-side signals from real data and then optimizes synthetic images with the frozen teacher \cite{DBLP:conf/nips/YinXS23}. A classical decoupled paradigm, e.g., SRe$^2$L, uses the following objective:
\begin{equation}
    \mathcal{L}
    =
    \mathcal{L}_{\mathrm{CE}}
    +
    \lambda_{\mathrm{BN}}\mathcal{L}_{\mathrm{BN}},
    \label{eq:base_objective}
\end{equation}
where $\mathcal{L}_{\mathrm{CE}}$ keeps teacher classification consistency and $\mathcal{L}_{\mathrm{BN}}$ matches stored BatchNorm (BN) statistics:
\begin{equation}
    \mathcal{L}_{\mathrm{BN}}(\tilde{x})
    =
    \sum_{l\in\mathcal{L}}
    \left(
    \left\|\mu_l-\mu_l^{\mathrm{BN}}\right\|_2^2+
    \left\|\sigma_l^2-(\sigma_l^{\mathrm{BN}})^2\right\|_2^2
    \right),
    \label{eq:bn_regularizer}
\end{equation}
where $\tilde{x}$ denotes the synthetic image being recovered, $\mu_l$ and $\sigma_l^2$ are its channel mean and variance at layer $l$, and $\mu_l^{\mathrm{BN}}$ and $(\sigma_l^{\mathrm{BN}})^2$ are fixed, globally accumulated channel-statistic targets from the frozen teacher.

\begin{figure*}[t]
    \centering
    \includegraphics[width=\textwidth,pagebox=cropbox]{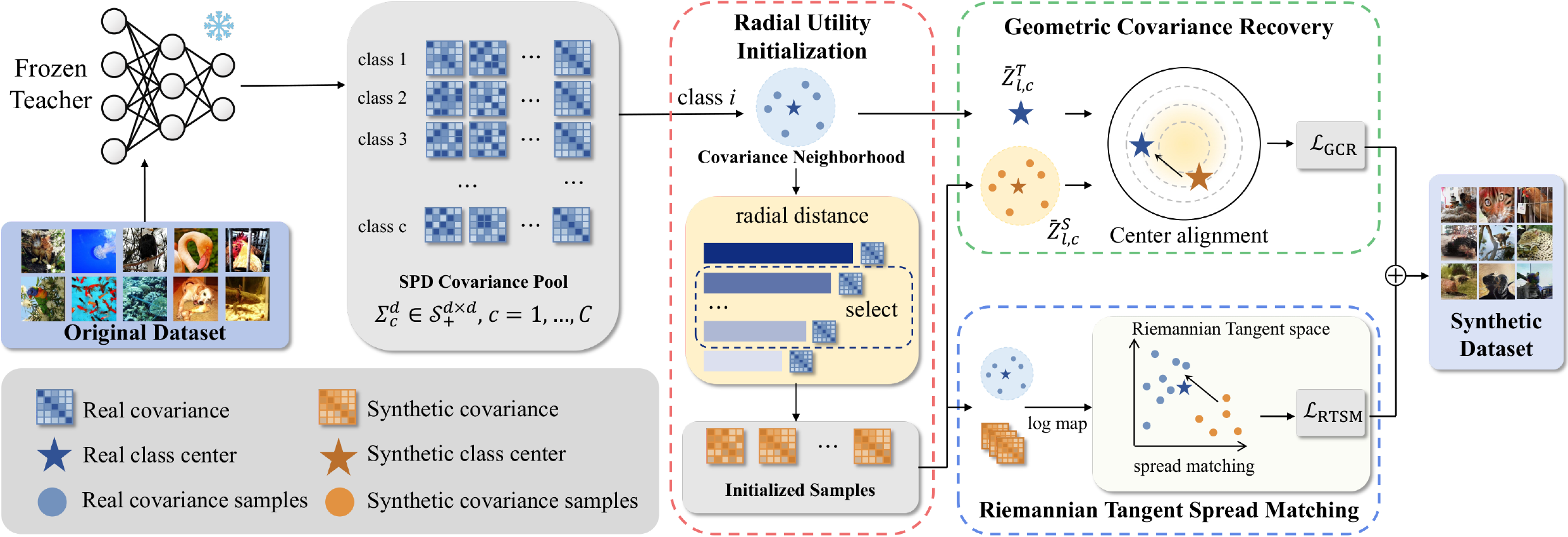}
    \caption{Overview of SPDMR. A frozen teacher maps real data into SPD covariance space, where RUI selects representative covariance neighborhoods, GCR aligns class-wise covariance centers, and RTSM matches tangent-space spread to recover a synthetic dataset with preserved class-wise covariance geometry.}
    \label{fig:method_overview}
\end{figure*}

\noindent\textbf{Covariance Marginalization Effect.}
The BN objective in Eqn.~\ref{eq:bn_regularizer} provides a form of the three limitations discussed in the Introduction~\cite{DBLP:conf/nips/YinXS23,DBLP:conf/icml/IoffeS15}.
The fixed targets $\mu_l^{\mathrm{BN}}$ and $(\sigma_l^{\mathrm{BN}})^2$ are indexed only by layer and accumulated globally, and therefore do not provide class-wise covariance centers.
Moreover, the variance term
$\sum_i(\sigma_{l,i}^2-(\sigma_{l,i}^{\mathrm{BN}})^2)^2$
matches channels independently, leaving their joint variation unspecified.
Images from the same class are optimized against the same fixed targets without an explicit constraint on how broadly the recovered samples should cover the class distribution.
To reveal how these limitations appear geometrically, we first connect BN statistics to the covariance structure of teacher responses.

We denote by $A_l(x)\in\mathbb{R}^{n_l\times d_l}$ the layer-$l$ teacher response matrix of image $x$ for one selected channel set, where $n_l$ is the number of spatial locations and $d_l$ is the number of selected channels. 
For readability, the group index is omitted; in implementation, this selected channel set is one channel group, and the losses are averaged over selected groups. 
BN statistics are computed from the channel responses of this matrix; therefore, we center the responses by their channel mean and form the unshrunk empirical covariance as in prior work \cite{DBLP:conf/eccv/YuS18,zhao2026loopquant}
\begin{equation}
    \begin{aligned}
    \mu_l(x)
    &=
    \frac{1}{n_l}A_l(x)^\top\mathbf{1},\quad
    \bar{A}_l(x)=A_l(x)-\mathbf{1}\mu_l(x)^\top,\\
    C_l(x)
    &=
    \frac{1}{n_l-1}
    \bar{A}_l(x)^\top\bar{A}_l(x),
    \end{aligned}
    \label{eq:activation_covariance}
\end{equation}
where $\mathbf{1}$ denotes an all-one vector over the $n_l$ spatial locations, while the scalar $1$ in $n_l-1$ is the standard degree-of-freedom correction for empirical covariance.
This centered representation connects the BN variance term to the covariance structure of teacher responses. The variance-covariance relation follows from the diagonal entries of Eqn.~\ref{eq:activation_covariance}:
\begin{equation}
    \left[C_l(x)\right]_{ii}
    =
    \frac{1}{n_l-1}
    \sum_{k=1}^{n_l}
    \left(A_{l,ki}(x)-\mu_{l,i}(x)\right)^2
    =
    \sigma_{l,i}^{2}(x).
    \label{eq:bn_variance_diagonal}
\end{equation}
Thus, the BN variance term constrains only the diagonal projection
$\Pi_{\mathrm{diag}}(C_l(x))$.
Different full covariance matrices can share the same diagonal entries, allowing BN statistics to match per-channel variances while leaving the off-diagonal dependencies---that is, how channels vary together---unconstrained~\cite{DBLP:conf/cvpr/GaoXWL19,DBLP:conf/cvpr/LiXWG18}.
The non-injectivity of this projection is further discussed in the appendix subsection \emph{Diagonal Ambiguity of BN Supervision}.

Having established this connection, we construct an SPD covariance representation from the teacher responses~\cite{DBLP:conf/eccv/YuS18,DBLP:conf/icml/HuangWSLC15,zhao2026all}.
For each channel group, we define the shrinkage covariance
\begin{equation}
    \begin{aligned}
    \Sigma_l(x)
    &=
    C_l(x)+\epsilon_{\mathrm{cov}} I
    =
    \frac{1}{n_l-1}
    \bar{A}_l(x)^{\top}\bar{A}_l(x)+\epsilon_{\mathrm{cov}} I ,
    \end{aligned}
    \label{eq:image_covariance}
\end{equation}
where $I$ is the $d_l\times d_l$ identity matrix and $\epsilon_{\mathrm{cov}}>0$ is a small shrinkage coefficient.
The shrinkage term ensures that $\Sigma_l(x)$ is symmetric positive definite and lies in $\mathbb{S}_{++}^{d_l}$, the manifold of $d_l\times d_l$ SPD matrices.
We represent these matrices in log-Euclidean tangent coordinates~\cite{arsigny2006log}:
\begin{equation}
    Z_l(x)
    =
    \log\Sigma_l(x),
    \label{eq:spd_distance}
\end{equation}
where $Z_l(x)$ is the log-Euclidean covariance representation of image $x$ at layer $l$.
In SPD covariance space, the three BN limitations become visible geometric effects.
Fig.~\ref{fig:cme_vis}(a) shows the effect of missing class-wise covariance centers: class covariance clouds are compared to a shared BN target, so their class centers are not explicitly recovered.
Fig.~\ref{fig:cme_vis}(b) illustrates the missing cross-channel interactions: the red BN-diagonal view constrains each channel through independent horizontal and vertical projections, whereas the blue full-covariance view follows the oblique direction along which the channels vary jointly.
Fig.~\ref{fig:cme_vis}(c) illustrates the missing intra-class coverage: recovered samples may concentrate near the class covariance center instead of covering the broader real class neighborhood.
Fig.~\ref{fig:cme_vis}(d) summarizes these effects as an overall contraction of class-wise covariance geometry.
We refer to this joint distortion as the \emph{Covariance Marginalization Effect} (CME), in which global BN supervision marginalizes class-wise covariance centers, cross-channel interactions, and intra-class coverage.
Accordingly, SPDMR addresses CME by explicitly recovering these class-wise covariance quantities during synthetic data optimization.

\subsection{Radial Utility Initialization}
\label{sec:rui}

Before recovery, the initialization of synthetic images determines which region of the teacher feature space is explored during optimization~\cite{DBLP:conf/nips/ShaoZCS24}. Random Gaussian noise provides little semantic structure~\cite{DBLP:conf/nips/YinXS23}, whereas uniformly sampling real images may introduce far-tail samples with atypical activation statistics~\cite{DBLP:conf/nips/ShaoZCS24}. We therefore introduce Radial Utility Initialization (RUI), which selects real images from a representative radial covariance band around each class covariance center.

For each real image $x_i$ with label $y_i=c$, we map its teacher-response covariance to log-Euclidean coordinates and define the class covariance center as
\begin{equation}
    \begin{aligned}
    Z_l(x_i)
    &=
    \log\Sigma_l(x_i),\\
    \bar{Z}^{T}_{l,c}
    &=
    \frac{1}{N_c}
    \sum_{i:y_i=c}
    Z_l(x_i),
    \qquad
    \bar{\Sigma}^{T}_{l,c}
    =
    \exp(\bar{Z}^{T}_{l,c}),
    \end{aligned}
    \label{eq:rui_center}
\end{equation}
where $N_c$ denotes the number of real images in class $c$, $\bar{Z}^{T}_{l,c}$ is the class covariance center in log-Euclidean coordinates, and $\bar{\Sigma}^{T}_{l,c}$ is its counterpart on the SPD manifold. We then measure each real image's radial distance to this center and retain a central-to-moderate band:
\begin{equation}
    \begin{aligned}
    r_{i,c}
    &=
    \sum_{l\in\mathcal{L}}
    \omega_l
    \left\|
    Z_l(x_i)-\bar{Z}^{T}_{l,c}
    \right\|_F,\\
    \mathcal{I}_c
    &=
    \{x_i\mid y_i=c,\,
    q_c(\tau_{\min})\le r_{i,c}\le q_c(\tau_{\max})\},
    \end{aligned}
    \label{eq:rui_band}
\end{equation}
where $q_c(\tau)$ denotes the $\tau$-quantile of the radial distances in class $c$. The lower bound avoids repeatedly selecting overly central and nearly identical prototypes, whereas the upper bound removes far-tail covariance outliers. Synthetic images are initialized from $\mathcal{I}_c$ using weak augmentation and small perturbations, with further details provided in the appendix subsection \emph{RUI Initialization Details}. In this way, RUI partially addresses limitation (i) by replacing class-agnostic initialization with representative, non-collapsed starts around class-specific covariance centers.

\subsection{Geometric Covariance Recovery}
\label{sec:gcr}

We recover class-wise covariance geometry through \emph{Geometric Covariance Recovery} (GCR), which aligns synthetic covariance centers with fixed teacher-side references. Following the decoupled recovery paradigm, these references are computed once from real data and remain fixed during recovery~\cite{DBLP:conf/nips/YinXS23}. They also coincide with the class covariance centers used by RUI, allowing GCR to continue from a consistent class-specific neighborhood.

\noindent\textbf{Frozen-teacher covariance references.}
We use the class covariance centers $\bar{Z}^{T}_{l,c}$ and $\bar{\Sigma}^{T}_{l,c}$ from Eqn.~\ref{eq:rui_center} as fixed teacher-side references. Unlike global BN targets, they define class-specific centers in log-Euclidean space and remain fixed during recovery~\cite{DBLP:conf/nips/YinXS23}.

\noindent\textbf{Synthetic covariance alignment.}
During recovery, a synthetic image $\tilde{x}_{c,m}$ is forwarded through the frozen teacher, producing its covariance representation $Z_l(\tilde{x}_{c,m})$ defined in Eqn.~\ref{eq:spd_distance}. For the synthetic samples of class $c$, we compute
\begin{equation}
    \bar{Z}^{S}_{l,c}
    =
    \frac{1}{M_c}
    \sum_{m:\tilde{y}_{m}=c}
    Z_l(\tilde{x}_{c,m}),
    \label{eq:gcr_syn_center}
\end{equation}
where $M_c$ is the number of synthetic samples of class $c$ in the current recovery batch. The RUI warm start places $\bar{Z}^{S}_{l,c}$ in a controlled neighborhood of the corresponding real class covariance center, while still allowing synthetic images to move as learnable variables. We then explicitly optimize this relation by matching real and synthetic centers in the log-Euclidean coordinates of Eqn.~\ref{eq:spd_distance}:
\begin{equation}
    \Delta_{l,c}^{\mathrm{GCR}}
    =
    \left\|
    \bar{Z}^{S}_{l,c}
    -
    \bar{Z}^{T}_{l,c}
    \right\|_F^2 .
    \label{eq:gcr_discrepancy}
\end{equation}
This form avoids treating covariance entries as unrelated Euclidean coordinates: the synthetic covariance is compared after mapping both sides to the tangent coordinates of the SPD covariance manifold introduced in \emph{Problem Definition}. Aggregating the discrepancy over selected layers and classes gives the covariance recovery loss $\mathcal{L}_{\mathrm{GCR}}$:
\begin{equation}
    \mathcal{L}_{\mathrm{GCR}}
    =
    \sum_{l\in\mathcal{L}}
    \sum_{c=1}^{C}
    \omega_l
    \left\|
    \bar{Z}^{S}_{l,c}
    -
    \bar{Z}^{T}_{l,c}
    \right\|_F^2 .
    \label{eq:gcr_loss}
\end{equation}
GCR restores class-wise covariance centers and within-group cross-channel dependencies beyond marginal BN statistics. Fixed teacher references restrict gradients to synthetic images through their covariance log maps~\cite{DBLP:conf/iccv/IonescuVS15}; the appendix further justifies this objective.

\subsection{Riemannian Tangent Spread Matching}
\label{sec:rtsm}

\newcommand{\MainResultsTable}{%
\begin{table*}[!t]
\centering

{%
\small
\setlength{\tabcolsep}{1.3pt}
\renewcommand{\arraystretch}{1.08}

\newcommand{\mainresult}[2]{%
  \mbox{\textbf{##1}\hspace{0.28em}{\scriptsize(\textcolor{blue}{##2})}}%
}
\newcommand{\subresult}[2]{
    \mbox{\underline{##1}\hspace{0.28em}{\scriptsize(\textcolor{blue}{##2})}}
}

\newcommand{\oursrow}[1]{%
  \rule[-0.45ex]{0pt}{2.65ex}##1%
}
\newcommand{\oursband}{%
  \makebox[0pt][l]{%
    \raisebox{-0.45ex}{\textcolor{retaRowGray}{\rule{0.945\textwidth}{2.65ex}}}%
  }%
}

\begin{tabular*}{\textwidth}{
@{\extracolsep{\fill}}
c
l
l
@{\hspace{3pt}\vrule width 0.35pt\hspace{4pt}}
ccc
@{\hspace{3pt}}
ccc
@{\hspace{3pt}}
ccc
@{}
}
\toprule

\multicolumn{1}{c}{%
  \multirow{2}{*}{\raisebox{-0.55ex}{Eval.}}}
&
\multicolumn{1}{c}{%
  \multirow{2}{*}{\raisebox{-0.55ex}{Method}}}
&
\multicolumn{1}{c}{%
  \multirow{2}{*}{\raisebox{-0.55ex}{Venue}}}
&
\multicolumn{3}{c}{CIFAR-100}
&
\multicolumn{3}{c}{Tiny-ImageNet}
&
\multicolumn{3}{c}{ImageNet-1K}
\\

\cmidrule(lr){4-6}
\cmidrule(lr){7-9}
\cmidrule(lr){10-12}

&
&
&
10 & 30 & 50
&
10 & 30 & 50
&
10 & 30 & 50
\\

\midrule

\multirow{7}{*}{\rotatebox{90}{ResNet-18}}
& SRe$^2$L
& \textit{NeurIPS'23}
& 27.0 & 45.0 & 50.2
& 16.1 & 34.4 & 41.1
& 21.3 & 39.9 & 46.8
\\

& RDED
& \textit{CVPR'24}
& 56.9 & 63.5 & 66.8
& 41.9 & 51.2 & 58.2
& 42.0 & 50.8 & 56.5
\\

& NRR-DD
& \textit{CVPR'25}
& 62.7 & 65.2 & 67.1
& 45.2
& \underline{54.0}
& \underline{61.2}
& 46.1
& 54.0
& \underline{60.2}
\\

& FADRM
& \textit{NeurIPS'25}
& \underline{67.4}
& \underline{69.8}
& \underline{71.0}
& 48.9
& \underline{54.0}
& 56.4
& 48.4
& \underline{56.4}
& 60.1
\\

& OGM
& \textit{CVPR'26}
& 60.8 & -- & 68.0
& 43.6 & -- & 59.1
& 39.4 & -- & 57.5
\\

& CIM
& \textit{ECCV'26}
& 61.7 & -- & 67.0
& \underline{50.9} & -- & 58.6
& \underline{48.7}
& --
& \underline{60.4}
\\

& \oursband\oursrow{\textbf{SPDMR}}
& \textbf{\textit{Ours}}
& \mainresult{69.8}{+2.4}
& \mainresult{71.8}{+2.0}
& \mainresult{73.9}{+2.9}
& \mainresult{52.6}{+1.7}
& \mainresult{56.3}{+2.3}
& \mainresult{62.4}{+1.2}
& \mainresult{50.0}{+1.3}
& \mainresult{58.4}{+2.0}
& \mainresult{61.8}{+1.4}
\\

\midrule

\multirow{7}{*}{\rotatebox{90}{ResNet-50}}
& SRe$^2$L
& \textit{NeurIPS'23}
& 22.4 & 46.3 & 52.8
& 15.7 & 35.0 & 42.2
& 28.4 & 48.3 & 55.6
\\

& RDED
& \textit{CVPR'24}
& 41.6 & 56.9 & 64.0
& 38.4 & 42.6 & 45.6
& 49.7 & 56.4 & 62.0
\\

& NRR-DD
& \textit{CVPR'25}
& 61.4 & 64.3 & 66.3
& 43.7 & 50.5 & 56.9
& 50.2 & 56.8 & 62.2
\\

& FADRM
& \textit{NeurIPS'25}
& \underline{66.5}
& \underline{69.9}
& \underline{71.5}
& \underline{47.3}
& \underline{53.9}
& \underline{57.0}
& \underline{54.5}
& \underline{61.9}
& 65.4
\\

& OGM
& \textit{CVPR'26}
& 59.0 & -- & 67.0
& 41.5 & -- & 55.0
& 43.1 & -- & 61.8
\\

& CIM
& \textit{ECCV'26}
& 60.8 & -- & 68.1
& 42.8 & -- & 55.6
& 54.3
& --
& \underline{65.9}
\\

& \oursband\oursrow{\textbf{SPDMR}}
& \textbf{\textit{Ours}}
& \mainresult{69.0}{+2.5}
& \mainresult{72.1}{+2.2}
& \mainresult{74.4}{+2.9}
& \mainresult{51.6}{+4.3}
& \mainresult{56.5}{+2.6}
& \mainresult{60.0}{+3.0}
& \mainresult{56.2}{+1.7}
& \mainresult{64.0}{+2.1}
& \mainresult{67.2}{+1.3}
\\

\midrule

\multirow{7}{*}{\rotatebox{90}{ResNet-101}}
& SRe$^2$L
& \textit{NeurIPS'23}
& 30.7 & 51.1 & 56.9
& 14.6 & 35.2 & 42.5
& 30.9 & 52.7 & 60.8
\\

& RDED
& \textit{CVPR'24}
& 54.1 & 62.0 & 67.9
& 22.9 & 33.5 & 41.2
& 48.3 & 55.5 & 61.2
\\

& NRR-DD
& \textit{CVPR'25}
& 58.3 & 62.2 & 65.1
& 26.1 & 36.8 & 46.2
& 51.3 & 58.4 & 64.3
\\

& FADRM
& \textit{NeurIPS'25}
& \underline{68.3}
& \underline{70.8}
& \underline{71.9}
& \underline{47.8}
& \underline{54.2}
& \underline{57.2}
& \underline{54.8}
& \underline{62.4}
& \underline{66.0}
\\

& OGM
& \textit{CVPR'26}
& 60.5 & -- & 68.5
& 42.0 & -- & 55.8
& 46.3 & -- & 63.7
\\

& CIM
& \textit{ECCV'26}
& 61.5 & -- & 68.8
& 42.5 & -- & 55.9
& 47.0 & -- & 64.6
\\

& \oursband\oursrow{\textbf{SPDMR}}
& \textbf{\textit{Ours}}
& \mainresult{70.6}{+2.3}
& \mainresult{72.9}{+2.1}
& \mainresult{74.6}{+2.7}
& \mainresult{53.0}{+5.2}
& \mainresult{56.7}{+2.5}
& \mainresult{60.0}{+2.8}
& \mainresult{56.6}{+1.8}
& \mainresult{64.6}{+2.2}
& \mainresult{67.9}{+1.9}
\\

\bottomrule
\end{tabular*}
}

\caption{Top-1 accuracy (\%) at IPC $\in\{10,30,50\}$; parentheses show SPDMR's gains over the runner-up.}
\label{tab:main_results}

\end{table*}%
}

To address limitation (iii), \emph{Riemannian Tangent Spread Matching} (RTSM) matches local coverage around GCR centers via log-Euclidean residuals~\cite{DBLP:journals/siammax/ArsignyFPA06,DBLP:journals/jmiv/Pennec06}, as defined below:
\begin{equation}
    \mathbf{v}_{l,c}(x)
    =
    \operatorname{vec}
    \left(
    Z_l(x)-\bar{Z}^{T}_{l,c}
    \right).
    \label{eq:rtsm_residual}
\end{equation}
Let $\mathbf{s}^{T}_{l,c}$ and $\mathbf{s}^{S}_{l,c}$ denote the corresponding coordinate-wise residual variances. Matching their standard-deviation scales gives the objective
\begin{equation}
    \mathcal{L}_{\mathrm{RTSM}}
    =
    \sum_{l\in\mathcal{L}}
    \sum_{c=1}^{C}
    \omega_l
    \left\|
    \sqrt{\mathbf{s}^{S}_{l,c}+\epsilon_{\mathrm{spr}}}
    -
    \sqrt{\mathbf{s}^{T}_{l,c}+\epsilon_{\mathrm{spr}}}
    \right\|_2^2 .
    \label{eq:rtsm_loss}
\end{equation}
Here $\epsilon_{\mathrm{spr}}$ stabilizes small entries, the square root limits dominant directions, real spreads are precomputed, and class-major batches estimate $\mathbf{s}^{S}_{l,c}$.

The regularizer combines GCR and RTSM:
\begin{equation}
    \mathcal{L}_{\mathrm{BN}}
    =
    \lambda\mathcal{L}_{\mathrm{GCR}}
    +
    (1-\lambda)\mathcal{L}_{\mathrm{RTSM}},
    \label{eq:geometric_recovery_loss}
\end{equation}
Here $\lambda$ balances center and spread matching. Together, RUI initializes representative class neighborhoods, GCR aligns class-wise SPD centers, and RTSM preserves local tangent spread in one frozen-teacher recovery.

\section{Experiments}

\subsection{Experimental Setup}
\noindent\textbf{Datasets and Networks.} We evaluate on CIFAR-100 \cite{CIFAR-10_100}, Tiny-ImageNet \cite{le2015tiny}, and ImageNet-1K \cite{DBLP:journals/ijcv/RussakovskyDSKS15}. Following decoupled distillation \cite{DBLP:conf/nips/YinXS23}, each synthetic set trains ResNet-18/50/101 \cite{DBLP:conf/cvpr/HeZRS16} from scratch and is tested on the official split.

\noindent\textbf{Baselines.} We compare with representative decoupled DD methods: SRe$^2$L \cite{DBLP:conf/nips/YinXS23}, RDED \cite{DBLP:conf/cvpr/SunSYL24}, NRR-DD \cite{DBLP:conf/cvpr/Tran0LDP25}, FADRM \cite{DBLP:journals/corr/abs-2506-24125}, OGM \cite{bo2026beyond}, and CIM \cite{shang2026condensing}. Reported results are used when available; ``--'' denotes unreported settings in Table~\ref{tab:main_results}.

\noindent\textbf{Implementation Details.} Unless otherwise noted, we follow the FADRM \cite{DBLP:journals/corr/abs-2506-24125} protocol with IPC budgets of 10, 30, and 50. SPDMR uses a frozen ResNet-18 teacher and Adam \cite{DBLP:journals/corr/KingmaB14}. CIFAR-100 and Tiny-ImageNet use 2,000 recovery iterations, batch size 100, and learning rate 0.05. Both the ImageNet-1K main-accuracy experiments and the efficiency benchmark use 1,000 recovery iterations, batch size 100, and learning rate 0.1. Student training uses dataset-specific recipes. We use a mixed RUI initialization strategy with sampling probability 0.25 and quantile bands $[0,0.95]$ for CIFAR-100/Tiny-ImageNet and $[0.05,0.60]$ for ImageNet-1K. Group-wise SPD covariance uses $\epsilon_{\mathrm{cov}}=10^{-3}$, RTSM uses $\epsilon_{\mathrm{spr}}=10^{-6}$, the group size is 16 with at most 8 groups per layer, and $\lambda=0.6$. The repeated-run results in the supplementary document report mean$\pm$standard deviation over five independently seeded runs, with both recovery and student-training seeds varied.

\MainResultsTable

\begin{center}
    \centering
    \setlength{\tabcolsep}{0pt}
    \renewcommand{\arraystretch}{0.70}
    \scriptsize
    \newlength{\figvisw}
    \setlength{\figvisw}{0.160\columnwidth}
    \newlength{\figmethodw}
    \setlength{\figmethodw}{0.040\columnwidth}
    \newcommand{\visimg}[1]{\includegraphics[width=\figvisw]{#1}}
    \newcommand{\twolabel}[2]{\begin{tabular}[c]{@{}c@{}}#1\\[-0.35ex]#2\end{tabular}}
    \newcommand{\methodlabel}[1]{\makebox[\figmethodw][c]{\rule{0pt}{\figvisw}\raisebox{\dimexpr0.5\figvisw-0.5\height+0.5\depth\relax}[0pt][0pt]{\rotatebox[origin=c]{90}{#1}}}}
    \begin{tabular}{@{}c*{6}{c}@{}}
    & \multicolumn{6}{c}{CIFAR-100} \\[-0.2ex]
    \methodlabel{SRe$^2$L}
    & \visimg{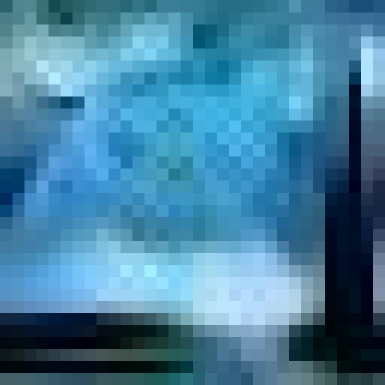}
    & \visimg{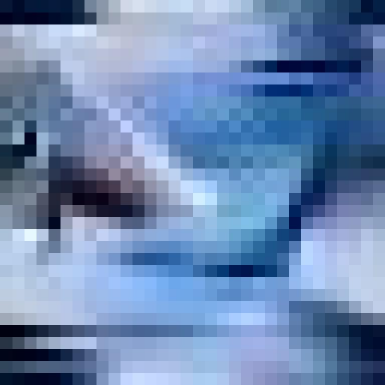}
    & \visimg{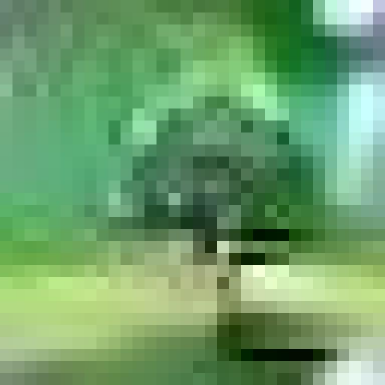}
    & \visimg{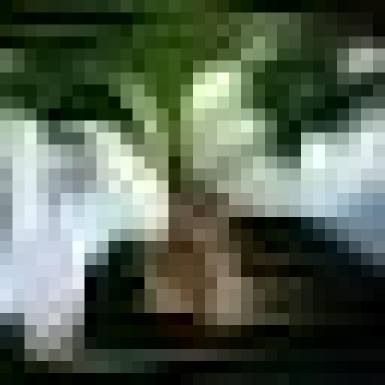}
    & \visimg{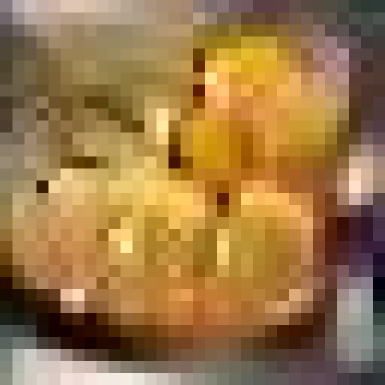}
    & \visimg{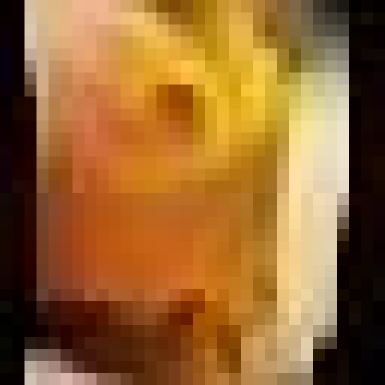} \\[-0.25ex]
    \methodlabel{SPDMR}
    & \visimg{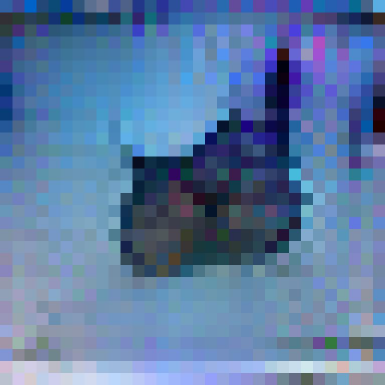}
    & \visimg{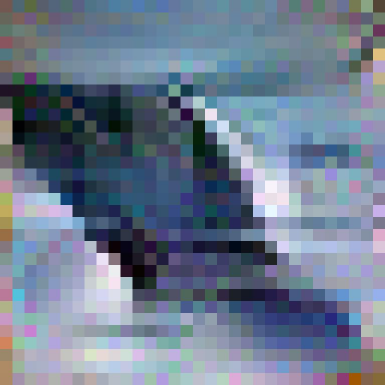}
    & \visimg{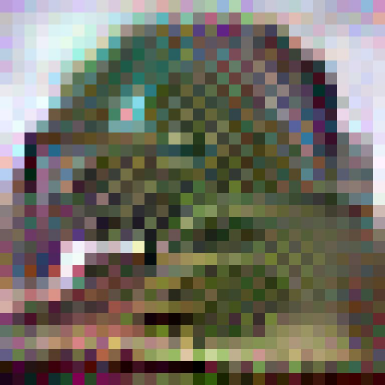}
    & \visimg{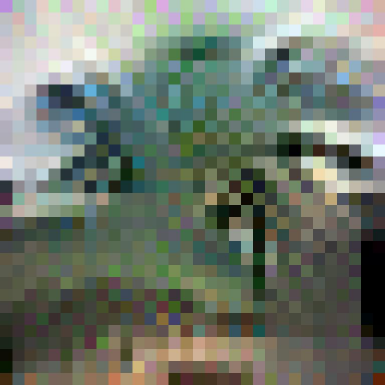}
    & \visimg{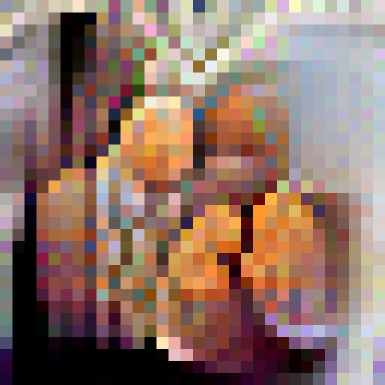}
    & \visimg{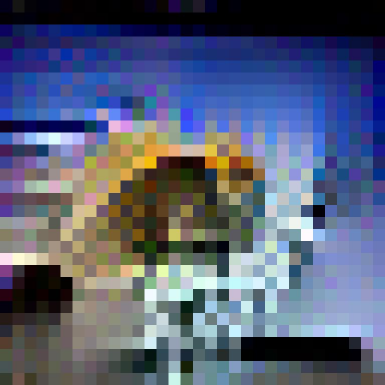} \\
    & Ray & Whale & \twolabel{Oak}{tree} & \twolabel{Palm}{tree} & Orange & Sunflower \\[8.0pt]
    & \multicolumn{6}{c}{ImageNet-1K} \\[-0.2ex]
    \methodlabel{SRe$^2$L}
    & \visimg{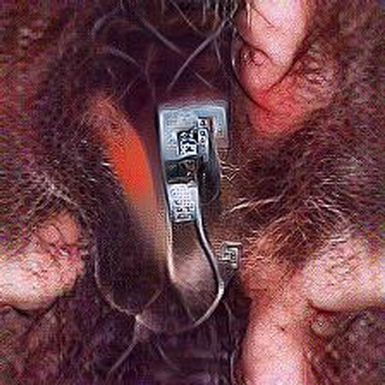}
    & \visimg{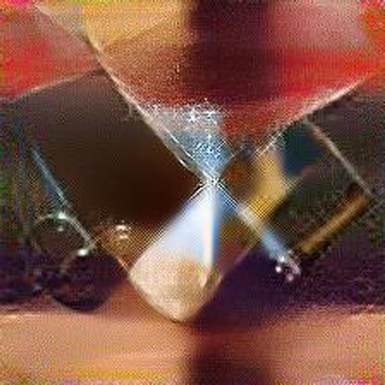}
    & \visimg{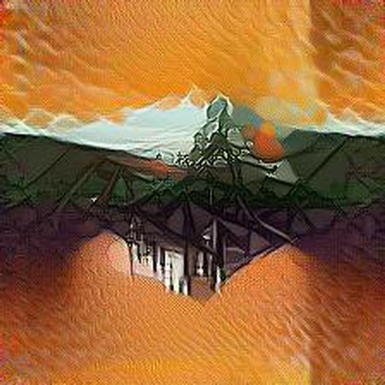}
    & \visimg{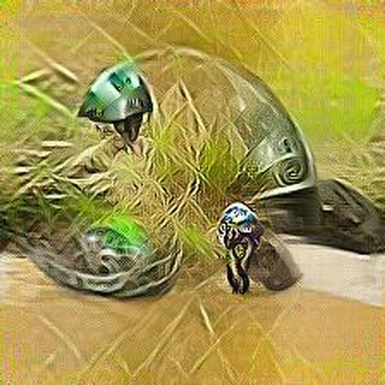}
    & \visimg{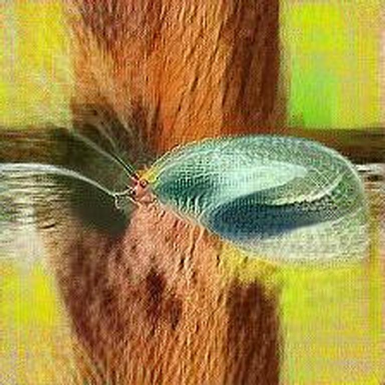}
    & \visimg{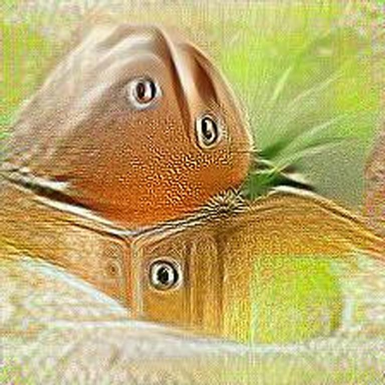} \\[-0.25ex]
    \methodlabel{SPDMR}
    & \visimg{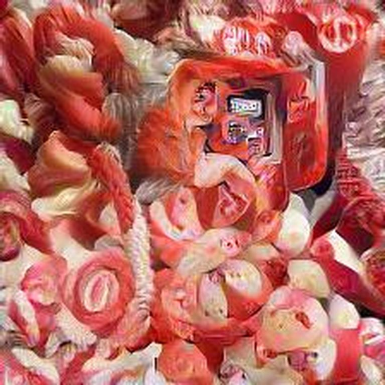}
    & \visimg{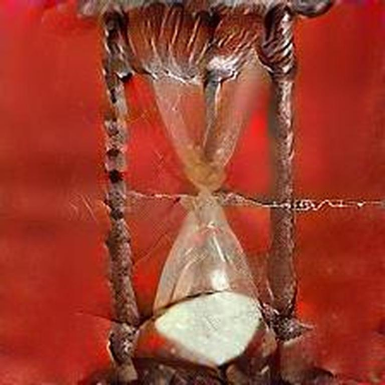}
    & \visimg{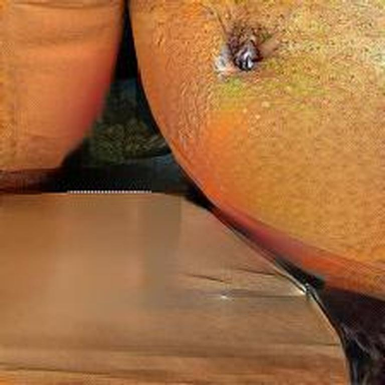}
    & \visimg{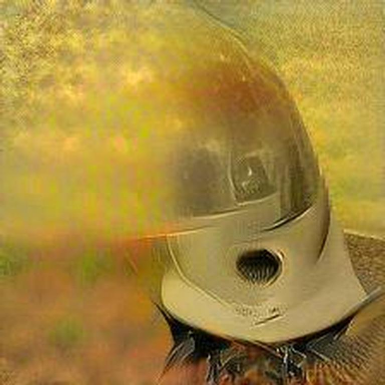}
    & \visimg{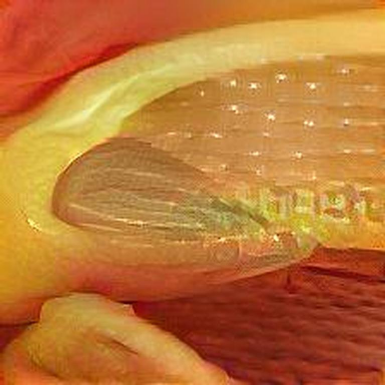}
    & \visimg{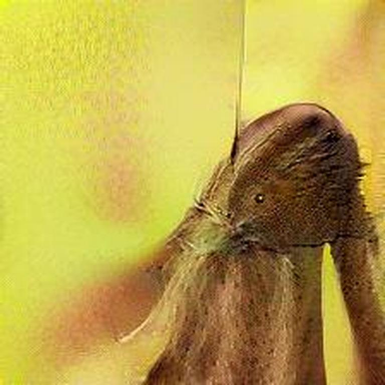} \\
    & \twolabel{Pay}{phone} & Hourglass & Orange & \twolabel{Crash}{helmet} & Lacewing & Ringlet
    \end{tabular}
    \captionof{figure}{Visual comparison of SRe$^2$L and SPDMR on selected CIFAR-100 and ImageNet-1K classes.}
    \label{fig:synthetic_visualization}
\end{center}

\subsection{Comparison with Baseline Methods}

\noindent\textbf{Main Results.}
Table~\ref{tab:main_results} compares SPDMR with recent decoupled baselines, including CIM where reported. Within this representative comparison, SPDMR consistently outperforms the listed baselines and improves over the corresponding runner-up by 2.3 percentage points on average. The advantage persists across dataset scales, IPC budgets, and evaluator capacities, with smaller but consistent margins on ImageNet-1K where recent large-scale baselines are strongest, supporting the benefit of class-wise SPD covariance recovery beyond BN-only matching.

\textbf{Cross-Architecture Generalization.}
Table~\ref{tab:cross_arch} ($\Delta$: gain over the runner-up) shows that SPDMR achieves the highest top-1 accuracy among the compared baselines for every evaluated student architecture. Beyond the ResNet-18/50/101~\cite{DBLP:conf/cvpr/HeZRS16} results in Table~\ref{tab:main_results}, its gains extend to compact CNNs~\cite{DBLP:conf/cvpr/SandlerHZZC18,DBLP:conf/eccv/MaZZS18}, transformer-based Swin-Tiny~\cite{DBLP:conf/iccv/LiuL00W0LG21}, and high-capacity Wide ResNet~\cite{DBLP:conf/bmvc/ZagoruykoK16}, despite their different architectural biases. These results indicate that preserving class-wise covariance geometry improves backbone-agnostic data quality rather than overfitting to one evaluator.

\begin{table}[!t]
\centering

{%
\small
\setlength{\tabcolsep}{2.2pt}
\renewcommand{\arraystretch}{1.00}

\begin{tabular*}{\columnwidth}{
@{\extracolsep{\fill}}
l
c
c
c
c
c
@{}
}
\toprule

\multicolumn{1}{c}{Architecture}
& Params.
& RDED
& FADRM
& SPDMR
& $\Delta$
\\

\midrule

ResNet-18
& 11.7M
& 42.0
& \underline{48.4}
& \textbf{50.0}
& \textcolor{blue}{+1.6}
\\

MobileNetV2
& 3.4M
& 34.4
& \underline{45.5}
& \textbf{47.0}
& \textcolor{blue}{+1.5}
\\

ShuffleNetV2-0.5$\times$
& 1.4M
& 19.6
& \underline{30.2}
& \textbf{32.0}
& \textcolor{blue}{+1.8}
\\

Swin-Tiny
& 28.0M
& 29.2
& \underline{39.1}
& \textbf{41.0}
& \textcolor{blue}{+1.9}
\\

Wide ResNet50-2
& 68.9M
& 50.0
& \underline{59.1}
& \textbf{60.9}
& \textcolor{blue}{+1.8}
\\

\bottomrule
\end{tabular*}
}

\caption{Cross-architecture ImageNet-1K results at IPC${}=10$; full results are in the supplement.}
\label{tab:cross_arch}

\end{table}

\textbf{Visualization Results.} SRe$^2$L~\cite{DBLP:conf/nips/YinXS23} often recovers the coarse class appearance but tends to blur object boundaries or repeat similar local patterns, especially for high-resolution ImageNet-1K categories. In contrast, SPDMR produces clearer semantic parts and more varied textures, supporting that covariance-aware recovery better preserves class-discriminative content and intra-class coverage in recovered images.

\begin{figure}[t]
    \centering
    \includegraphics[width=\columnwidth]{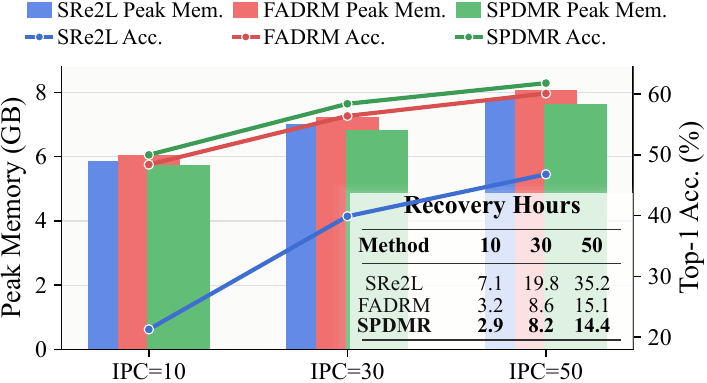}
    \caption{ImageNet-1K accuracy, peak memory, and recovery GPU-hours on one RTX 4090; one-time reusable preprocessing is excluded.}
    \label{fig:training_consumption}
\end{figure}

\textbf{Training Consumption.}
SPDMR achieves higher accuracy across IPC budgets with peak memory close to, and slightly below, SRe$^2$L~\cite{DBLP:conf/nips/YinXS23}; FADRM~\cite{DBLP:journals/corr/abs-2506-24125} uses slightly more peak memory and remains less accurate. All SPDMR, SRe$^2$L, and FADRM runtime values were directly measured on the same single NVIDIA RTX 4090 under the matched ImageNet-1K setting above, so GPU-hours equal wall-clock hours. At IPC${}=10/30/50$, SPDMR requires $2.9/8.2/14.4$ recovery GPU hours, reducing the corresponding SRe$^2$L cost by approximately $59\%$ while remaining slightly more efficient than FADRM. Figure~\ref{fig:training_consumption} reports recovery optimization only and excludes the one-time covariance-reference extraction and RUI preparation; their cached outputs are reused across IPC budgets and repeated runs. The supplementary document reports these one-time costs separately.

\begin{figure}[t]
    \centering
    \includegraphics[width=0.90\columnwidth]{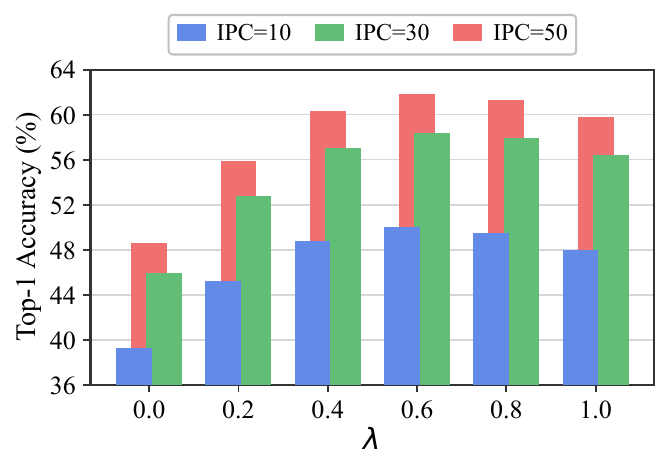}
    \caption{Effect of $\lambda$ on ImageNet-1K with RUI.}
    \label{fig:hyperparameter_analysis}
\end{figure}

\subsection{Ablation and Hyperparameter Analysis}
\textbf{Component Combination Evaluation.}
We evaluate all component combinations across three datasets at IPC${}=50$, using SRe$^2$L-style BN recovery as the baseline~\cite{DBLP:conf/nips/YinXS23}. GCR yields the largest standalone gain, with improvements of $20.6$, $18.3$, and $11.8$ points on CIFAR-100, Tiny-ImageNet, and ImageNet-1K, respectively, confirming center recovery as the primary missing signal. RTSM is weaker alone but becomes effective after GCR aligns the class centers, while RUI improves initialization. The full model performs best across all datasets; Table~\ref{tab:ablation_components} reports gains over the all-off baseline.

\begin{table}[!t]
\centering

{%
\small
\setlength{\tabcolsep}{1.8pt}
\renewcommand{\arraystretch}{1.00}

\newcommand{\abgainresult}[2]{%
  \mbox{#1\,{\scriptsize (\textcolor{blue}{#2})}}%
}

\newcommand{\abhead}[1]{%
  \begin{tabular}[c]{@{}c@{}}
    #1
  \end{tabular}%
}

\begin{tabular*}{\columnwidth}{
@{\extracolsep{\fill}}
c
c
c
|
c
c
c
@{}
}
\toprule

\abhead{RUI}
& \abhead{GCR}
& \abhead{RTSM}
& \abhead{CIFAR-100}
& \abhead{Tiny-\\ImageNet}
& \abhead{ImageNet-\\1K}
\\

\midrule

$\times$
& $\times$
& $\times$
& 50.2
& 41.1
& 46.8
\\

$\checkmark$
& $\times$
& $\times$
& \abgainresult{51.0}{+0.8}
& \abgainresult{42.0}{+0.9}
& \abgainresult{47.5}{+0.7}
\\

$\times$
& $\checkmark$
& $\times$
& \abgainresult{70.8}{+20.6}
& \abgainresult{59.4}{+18.3}
& \abgainresult{58.6}{+11.8}
\\

$\times$
& $\times$
& $\checkmark$
& \abgainresult{51.6}{+1.4}
& \abgainresult{42.6}{+1.5}
& \abgainresult{47.8}{+1.0}
\\

$\checkmark$
& $\checkmark$
& $\times$
& \abgainresult{72.3}{+22.1}
& \abgainresult{61.2}{+20.1}
& \abgainresult{59.8}{+13.0}
\\

$\checkmark$
& $\times$
& $\checkmark$
& \abgainresult{52.4}{+2.2}
& \abgainresult{43.5}{+2.4}
& \abgainresult{48.6}{+1.8}
\\

$\times$
& $\checkmark$
& $\checkmark$
& \abgainresult{72.8}{+22.6}
& \abgainresult{61.6}{+20.5}
& \abgainresult{60.6}{+13.8}
\\

$\checkmark$
& $\checkmark$
& $\checkmark$
& \abgainresult{\textbf{73.9}}{+23.7}
& \abgainresult{\textbf{62.4}}{+21.3}
& \abgainresult{\textbf{61.8}}{+15.0}
\\

\bottomrule
\end{tabular*}
}

\caption{Component ablation at IPC${}=50$.}
\label{tab:ablation_components}

\end{table}

\noindent\textbf{Ablation on $\lambda$.}
At IPC${}=50$, $\lambda=0/0.6/1.0$ yields $48.6/61.8/59.8\%$. Since $\lambda=0$ removes GCR and $\lambda=1$ removes RTSM, the optimum at $\lambda=0.6$ shows that covariance-center alignment and tangent-spread supervision are complementary. We therefore use $\lambda=0.6$ throughout.

\FloatBarrier

\section{Conclusion}
We studied decoupled dataset distillation through class-wise covariance geometry and identified the Covariance Marginalization Effect, where BN-statistic recovery discards class-conditioned covariance structure and contracts intra-class coverage. We proposed SPDMR to recover synthetic data on the SPD covariance manifold via covariance-aware initialization, class-wise center alignment, and tangent-space spread preservation. Experiments show consistent gains over strong baselines, better cross-architecture transfer, favorable training consumption, and clearer qualitative diversity. More broadly, our results suggest that preserving class-conditioned covariance structure is essential for improving the fidelity, diversity, and cross-architecture transferability of distilled datasets.

\textbf{Limitations.}
SPDMR still depends on a frozen teacher and precomputed covariance references. Although channel grouping controls the cost of full covariance modeling, the group size introduces a trade-off between geometric fidelity and computational efficiency. Future work can explore adaptive grouping or low-rank SPD approximations and extend covariance-aware recovery to broader teacher-student settings and dense prediction tasks.

\section*{Acknowledgments}
This work was supported by the National Natural Science Foundation of China (Grant Nos. 62601135 and 62602094) and the Fundamental Research Funds for the Central Universities (Grant No. ZYGX2026J033).

\bibliography{aaai2027}

\end{document}